\documentclass[twoside,11pt]{article}

\usepackage[abbrvbib,preprint]{jmlr2e}

\usepackage{amsmath}%
\usepackage{xcolor}%
\usepackage{booktabs}%
\usepackage{cleveref}%
\usepackage{float}%

\usepackage[colorinlistoftodos,textsize=scriptsize]{todonotes}
\setuptodonotes{backgroundcolor=gray!8, bordercolor=gray!35, linecolor=gray!35, textcolor=gray!75!black, noshadow}
\normalmarginpar

\makeatletter
\long\def\@makecaption#1#2{%
  \vskip 10pt
  \setbox\@tempboxa\hbox{#1: #2}%
  \ifdim \wd\@tempboxa >\hsize
    #1: #2\par
  \else
    \hbox to\hsize{\hfil\box\@tempboxa\hfil}%
  \fi}
\makeatother

\newcommand{\method}{CARDIO}

\newif\ifpreprint
\preprinttrue

\newif\ifanonymous

\newcommand{\selfcitep}[2][]{%
  \ifanonymous
    \if\relax\detokenize{#1}\relax[anonymized]\else\citep[anonymized]{#1}\fi
  \else
    \if\relax\detokenize{#1}\relax\citep{#2}\else\citep{#1,#2}\fi
  \fi}

\usepackage{lastpage}

\ShortHeadings{CARDIO: An Echocardiography Foundation Model}{Wei, Guo, Zaman, Chen, Wu, Liu and Yang}
\firstpageno{1}

\begin{document}

\title{CARDIO: An Echocardiography Foundation Model \\ through Decoupled Self-supervised Learning of \\ Cardiac Structure and Motion}

\author{%
\centering
\name Xiyuan~Wei\(^{1,*}\) \hspace{1em} Siqi~Guo\(^{1,*}\) \hspace{1em} Fahim~Ahmed~Zaman\(^{2}\) \hspace{1em} Yuyi Chen\(^{3}\) \\[3pt]
Xiaodong~Wu\(^{2}\) \hspace{1.5em} Kan~Liu\(^{3}\) \hspace{1.5em} Tianbao~Yang\(^{1,\dagger}\) \endgraf
\vskip 8pt
\small\rm \(^{1}\)Texas A\&M University \hspace{1.2em} \(^{2}\)The University of Iowa \hspace{1.2em} \(^{3}\)Washington University in St.~Louis \\[2pt]
\(^{*}\)Equal contribution \hspace{1.2em} \(^{\dagger}\)Correspondence to \texttt{tianbao-yang@tamu.edu} \endgraf
}


\maketitle

\begin{abstract}
Echocardiography is central to assessing cardiac structure and function. Large collections of clinical echocardiograms enable the development of foundation models through self-supervised learning. However, learning representations that capture both clinically meaningful structural features and myocardial motion remains challenging because these complementary aspects require modeling distinct spatial and temporal patterns. We introduce \method{}, an echocardiography foundation model trained using a novel self-supervised paradigm that decouples spatial and temporal representation learning into separate stages. We pretrained \method{} on 536K echocardiograms from 15K patients without diagnostic labels or text reports and evaluated it across seven downstream tasks. \method{} outperformed existing echocardiography foundation models pretrained on substantially larger datasets with weak supervision. On two clinically challenging diagnoses, differentiating acute myocardial infarction (AMI) from takotsubo syndrome (TTS) and detecting atrial septal defect (ASD), fine-tuning \method{} achieved cross-validated AUROCs of 0.851 and 0.819 respectively, compared with 0.817 and 0.809 for the best existing foundation models.

\end{abstract}


\newcommand{\summaryfigure}{%
\begin{figure}[htb]
  \centering
  \includegraphics[width=\textwidth]{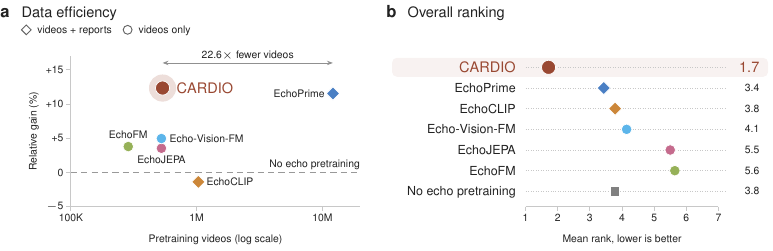}
  \caption{\textbf{\method{} outperforms existing echocardiography foundation models with a fraction of their pretraining data.}
    ``No echo pretraining'' is the fine-tuned model with the same architecture of \method{} without echocardiography pretraining.
    \textbf{a}, Relative gain over no echo pretraining (averaged over the seven tasks) against the number of pretraining videos (log scale).
    \textbf{b}, Mean rank of each model across the seven tasks, where 1 is best.
    The score of each model on each task is its mean over $n=3$ fine-tuning seeds.}
  \label{fig:summary}
\end{figure}}

\ifpreprint\summaryfigure\fi

\section{Introduction}

Echocardiography is one of the most widely used cardiac imaging modalities and provides dynamic visualization of cardiac anatomy and function across a broad range of cardiovascular disorders. Advances in AI have enabled automated assessment of echocardiographic measurements~\citep{zhang2018fully,duffy2022high,sahashi2025artificial}, ventricular function~\citep{ouyang2020video,he2023blinded,tromp2022automated,tokodi2023deep} and cardiac disease~\citep{goto2021artificial,holste2023severe,laumer2022assessment,kusunose2020deep}.
However, many such models are developed for individual clinical tasks relying on task-specific supervision, which limits them to the scale of labeled data and prevents them from adapting to new tasks.

More recently, foundation models have sought to learn general-purpose representations that can be adapted across multiple echocardiographic applications~\citep{christensen2024vision,holste2024efficient,holste2025complete,kim2025echofm,zhang2025echo,vukadinovic2026comprehensive,munim2026echojepa}.  These approaches first pretrain a model on a large-scale dataset using self-supervised representation learning, without task-specific labels. The pretrained model is then adapted to downstream tasks through fine-tuning on a labeled dataset. Besides the convenience of adapting to different tasks, it has been shown that fine-tuning foundation models achieves comparable or even better performance than learning task-specific models from scratch on small labeled datasets~\citep{vukadinovic2026comprehensive}.

\begin{figure}[tb]
    \centering
    \includegraphics[width=\textwidth]{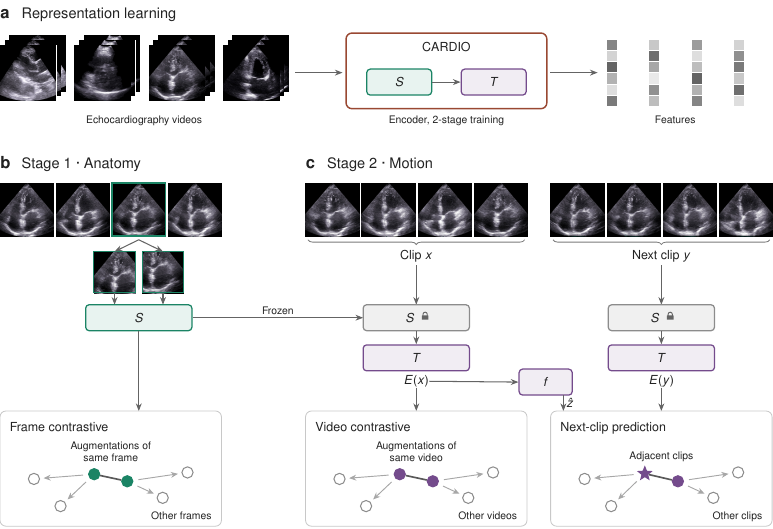}
    \caption{\textbf{Overview of \method{}.}
    \textbf{a}, \method{} encodes each echocardiography video clip $x$ into a low-dimensional feature with a spatial encoder $S$ followed by a temporal encoder $T$. It is pretrained without labels or reports on 536K videos from 15K patients (MIMIC-IV-Echo, EchoNet-Dynamic and CAMUS).
    \textbf{b}, Stage 1 trains $S$ on single frames. Frame contrastive learning pulls together two augmentations of the same frame and pushes apart the other frames in the batch.
    \textbf{c}, Stage 2 freezes $S$ and trains $T$ on video clips. Video contrastive learning pulls $E(x)=T(S(x))$ towards $E(x')$, the embedding of a second augmentation of the same video, and away from other videos. Next-clip prediction maps $E(x)$ to $\hat z = f(E(x))$ to identify $E(y)$, the embedding of the next clip $y$ of the same video, among the other clips in the batch.}
    \label{fig:overview}
\end{figure}

Recent video-based echocardiography foundation models have largely adapted self-supervised learning methods developed for natural images or videos, including contrastive learning~\citep{holste2024efficient}, masked video modeling~\citep{kim2025echofm,zhang2025echo} and latent prediction of masked spatiotemporal regions~\citep{munim2026echojepa}. Despite differences in objectives and pretraining data, these approaches share a common design: the video encoder is trained end to end, so spatial and temporal representations are learned jointly under a single objective.

Echocardiographic interpretation, however, mainly depends on two complementary forms of imaging information: {\it cardiac anatomy} at individual phases of the cardiac cycle, such as chamber size, wall thickness and valve position, and {\it cardiac motion} across the cycle, such as the timing and regional pattern of contraction and relaxation~\citep{chang2024deep}. These impose distinct learning requirements. Capturing anatomical details demands fine structural discrimination within a frame, whereas capturing motion demands modeling how those structures change across frames. A single joint objective targets neither explicitly, and end-to-end training may favor whichever cues most readily reduce the loss, with no guarantee that the learned representation captures both detailed anatomy and cardiac dynamics. This motivates a new training paradigm for echocardiography that establishes anatomical representations first and then captures the motion of the heart, with separate objectives.

To meet these complementary learning requirements, we separate the pretraining into two stages, a spatial pretraining stage and a temporal pretraining stage, each with objectives tailored to the information it aims to capture (\Cref{fig:overview}).
In the first stage, a spatial encoder is trained on individual frames with standard  contrastive learning, which pulls together augmented views of the same frame and pushes apart those of different frames. In the second stage, the spatial encoder is frozen and a temporal encoder is trained on top of the encoded frame-level features. In this way, the pretrained spatial encoder preserves the learned anatomy and provides a stable input space, so that the temporal pretraining stage is dedicated to learning cardiac motion.

The temporal pretraining stage learns cardiac motion in two complementary ways: video-level contrastive learning and next-clip prediction in the latent space. The contrastive objective pulls together the representations of augmented views of the same video clip and pushes apart those of different clips, so that each video  clip is encoded by what distinguishes it from the others. Next-clip prediction targets more directly how the heart changes over time: given a video clip, a lightweight predictor is trained to identify its true next clip among many false candidates, using only video  clip representations.

We pretrained \method{} without labels or text reports on 536K echocardiography videos from 15K patients, pooled from three publicly available datasets: namely MIMIC-IV-Echo~\citep{gow2026mimic}, EchoNet-Dynamic~\citep{ouyang2020video} and CAMUS~\citep{leclerc2019deep}. We evaluated \method{} on seven tasks that draw on spatial and temporal information, ranging from the assessment of cardiac structure and function to disease-specific diagnosis; four use data not seen during pretraining. Of particular interest are two disease diagnoses in distinct patient populations. The first is the differentiation of acute myocardial infarction (AMI) from takotsubo syndrome (TTS): the two conditions present with similar symptoms and electrocardiographic and laboratory findings, and clinicians distinguish them on echocardiography largely by their distinct patterns of regional wall motion, making the task a demanding test of whether a model has learned detailed myocardial motion. The second is the detection of atrial septal defect (ASD), a congenital defect of the interatrial septum whose left-to-right shunt causes volume overload of the right atrium and right ventricle, in contrast with the acquired diseases of the left ventricle in AMI and TTS. Overall, \method{} outperformed existing echocardiography foundation models, including those pretrained with paired clinical reports on more than 20 times as many videos. On AMI versus TTS, fine-tuning \method{} on the AmSC dataset~\selfcitep{chen2026nomogram,zaman2026motion} yielded substantial improvements over both existing foundation models and prior studies~\selfcitep[laumer2022assessment]{zaman2021spatio,zaman2024deep,zaman2026motion}, and on ASD detection it also achieved the highest AUROC among all models. Controlled comparisons showed that staged training outperformed joint training and that next-clip prediction improved the learning of cardiac motion. These results suggest that, for echocardiography foundation models, a training paradigm designed to learn anatomy and motion can matter as much as the scale of pretraining data.

\ifpreprint\else\summaryfigure\fi

\section{Results}

\textbf{Overall performance across echocardiographic tasks.} We evaluated \method{} by fine-tuning it with a task-specific head adapted to each specific task (see \hyperref[sec:eval]{Evaluation}). We considered seven downstream tasks, chosen to probe both cardiac structure and cardiac motion. Three concern structure: view classification, cardiac structure segmentation and estimation of left ventricular dimensions. Four concern motion: detection of the end-diastolic (ED) and end-systolic (ES) frames, estimation of left ventricular ejection fraction (LVEF), detection of atrial septal defect (ASD), and differentiation of AMI from TTS.

View classification used the dataset EV9V~\citep{gou2026spatio}, estimation of left ventricular dimensions used EchoNet-LVH~\citep{duffy2022high}, detection of ASD used CardiacNet-ASD~\citep{yang2024cardiacnet} and the differentiation of AMI from TTS used the AmSC dataset, a private cohort from \ifanonymous two US academic medical centers\else the hospitals of the University of Iowa and Washington University in St.~Louis\fi. These datasets were not used to pretrain \method{}. Cardiac structure segmentation and ED/ES detection along with LVEF estimation used the CAMUS and EchoNet-Dynamic datasets, respectively. On EV9V, CAMUS, EchoNet-LVH and EchoNet-Dynamic, we used the split released with each dataset; on CardiacNet-ASD and AmSC, we used five-fold cross-validation. Every model was fine-tuned on every task with three random seeds, and we report the mean and standard deviation (s.d.) over the seeds (see~\hyperref[sec:eval]{Evaluation}).

\begin{figure}[tbp]
    \centering
    \includegraphics[width=\textwidth]{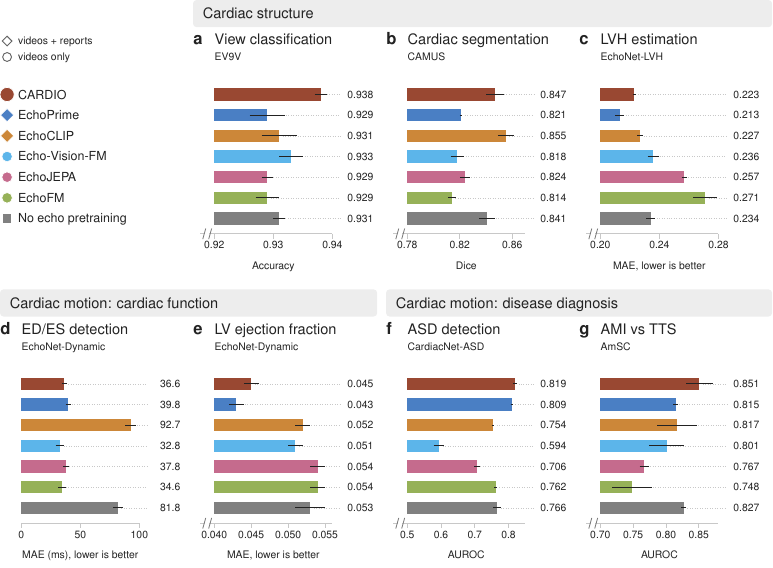}
    \caption{\textbf{Comparison with existing echocardiography foundation models on tasks that rely on cardiac structure and cardiac motion.}
    ``No echo pretraining'' refers to the supervised baseline that trains the same network architecture with the frame encoder initialized from DFN2B-CLIP, an image model pretrained on natural images, without echocardiography pretraining.
    Bars show the mean and error bars the s.d. over $n=3$ fine-tuning runs with different random seeds. The number of test videos is given in parentheses. On CardiacNet-ASD (\textbf{f}) and AmSC (\textbf{g}), every video was tested once under five-fold cross-validation, and the score of a run is the mean AUROC over the five test folds.
    \textbf{a}, Accuracy of view classification on EV9V (888 videos from 127 patients).
    \textbf{b}, Dice coefficient of cardiac structure segmentation on CAMUS (100 videos from 50 patients).
    \textbf{c}, Mean absolute error of LVH estimation on EchoNet-LVH (343 videos).
    \textbf{d}, Mean absolute error (ms) of end-diastole (ED) and end-systole (ES) detection on EchoNet-Dynamic (1,277 videos).
    \textbf{e}, Mean absolute error of LVEF regression on EchoNet-Dynamic (1,277 videos).
    \textbf{f}, AUROC of ASD detection on CardiacNet-ASD (226 videos), which no model saw during pretraining.
    \textbf{g}, AUROC of AMI versus TTS classification on the AmSC dataset (1,142 videos from 1,142 patients), which no model saw during pretraining.
    }
    \label{fig:benchmark}
\end{figure}

We compared \method{} with five echocardiography foundation models, EchoCLIP~\citep{christensen2024vision}, EchoPrime~\citep{vukadinovic2026comprehensive}, EchoFM~\citep{kim2025echofm}, Echo-Vision-FM~\citep{zhang2025echo} and EchoJEPA~\citep{munim2026echojepa}.
EchoCLIP was pretrained on frames, so we used the average of the frame embeddings across all frames in a video clip as the clip embedding, following the practice in the EchoCLIP paper.
We also included a direct supervised training baseline as a reference without echocardiography pretraining, which has the same network structure as \method{} with the frame-level encoder initialized from DFN2B-CLIP~\citep{fang2024data}. All models were fine-tuned with the same protocol (see~\hyperref[sec:eval]{Evaluation}). \Cref{fig:summary}a summarizes the improvement of each model relative to the reference without echocardiography pretraining averaged across the seven tasks, against the number of videos used to pretrain it. \Cref{fig:summary}b shows the mean rank of the seven models across the seven tasks, where 1 is best. Compared with the baseline without echocardiography pretraining, \method{} achieved the largest mean gain, 12.3\%, followed by EchoPrime at 11.5\%, whereas the gains of the other four foundation models ranged from $-1.4\%$ to 5.0\% (\Cref{fig:summary}a). \method{} also achieved the best mean rank (1.7), followed by EchoPrime (3.4), while EchoCLIP and the reference tied at 3.8 (\Cref{fig:summary}b). It is worth noting that EchoPrime was pretrained on 22.6 times as many videos (12.1M) as \method{} (536K). Echo-Vision-FM and EchoJEPA were pretrained on MIMIC-IV-Echo alone (525K videos), a number of videos similar to that of \method{}, and gained 5.0\% and 3.5\% over the baseline without echocardiography pretraining, respectively.

\Cref{fig:benchmark} shows the performance of each model on each task, with the tasks that rely on cardiac structure in the top row and those relying on cardiac motion in the bottom row. \method{} ranked first or second on the three structure-related tasks. View classification, which assigns each EV9V video to one of nine transthoracic views and is typically the first step of automated interpretation~\citep{zhang2018fully}, requires recognizing which cardiac structures are in the imaging plane; all models reached 92.9--93.8\% accuracy, with \method{} the highest (\Cref{fig:benchmark}a). Segmentation of the left ventricular cavity, left ventricular myocardium and left atrium on CAMUS~\citep{leclerc2019deep} requires delineating anatomy at the pixel level. \method{} achieved the second best mean Dice coefficient of 0.847, compared with 0.855 for EchoCLIP (\Cref{fig:benchmark}b). Estimation of left ventricular wall thickness and internal diameters on EchoNet-LVH, used to identify left ventricular hypertrophy and dilation~\citep{duffy2022high}, requires anatomical detail at the scale of the ventricular walls. For this task, \method{} achieved a mean absolute error of 0.223\,cm, slightly worse than  0.213\,cm for EchoPrime (\Cref{fig:benchmark}c).

The tasks relying on cardiac motion comprise two of cardiac function, ED and ES detection and LVEF estimation (\Cref{fig:benchmark}d,e), and two of disease diagnosis, ASD detection and AMI versus TTS (\Cref{fig:benchmark}f,g). \method{} ranked first on both disease tasks, second on LVEF estimation and third on ED and ES detection. Detection of the ED and ES frames of EchoNet-Dynamic videos requires the representation to retain when the events of the cardiac cycle occur. \method{} achieved a mean absolute error of 36.6\,ms, behind Echo-Vision-FM (32.8\,ms) and EchoFM (34.6\,ms), the two models pretrained by masked video modeling (\Cref{fig:benchmark}d).
EchoCLIP achieved a mean absolute error of 92.7\,ms, more than twice those of the other echo-specific foundation models. This is because it had no temporal modeling and was unable to compare left ventricular volume across frames.
For LVEF estimation on EchoNet-Dynamic, \method{} achieved a mean absolute error of 4.5 percentage points, comparable with 4.3 for EchoPrime (\Cref{fig:benchmark}e). We examine the two disease tasks, detection of ASD and differentiation of AMI from TTS, in detail below.

\begin{figure}[tbp]
  \centering
  \includegraphics[width=\textwidth]{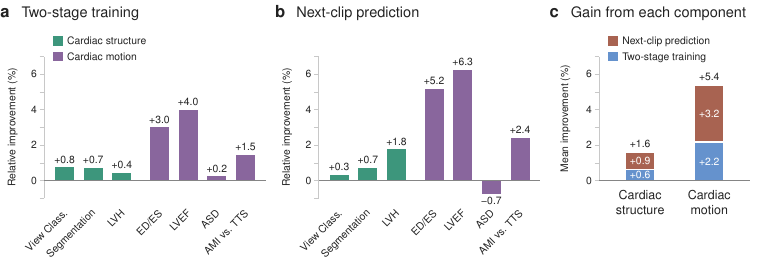}
  \caption{\textbf{Effect of two-stage training and next-clip prediction.}
    \textbf{a}, Relative improvement on each task from two-stage training over joint training.
    \textbf{b}, Relative improvement on each task from next-clip prediction over the two-stage model without it.
    \textbf{c}, Relative improvement from adding each component, averaged over the tasks of cardiac structure and of cardiac motion; both components are measured relative to joint training.
    Improvements are computed from the mean over $n=3$ fine-tuning seeds of each model on each task.
    }
  \label{fig:ablation}
\end{figure}

\textbf{Detection of ASD.} ASD detection is a hard clinical task as its diagnosis requires analyzing both anatomy and motion: the defect and the enlarged right heart, together with the abnormal septal motion of right ventricular volume overload~\citep{silvestry2015guidelines}. We finetuned \method{} on CardiacNet-ASD~\citep{yang2024cardiacnet}, 226 apical four-chamber videos (96 with ASD and 130 without) collected at four hospitals. This dataset was not used during pretraining of any of the evaluated models. \method{} achieved the best AUROC of 0.819 on this task, compared with 0.809 for the strongest baseline EchoPrime (\Cref{fig:benchmark}f). This demonstrates the strong ability of capturing both anatomy and motion simultaneously.

\textbf{Differentiation of AMI from TTS.} We examined AMI versus TTS classification in greater detail since it extends the evaluation to a clinically challenging disease-specific diagnosis. These conditions can have overlapping clinical and electrocardiographic presentations, while the distribution of regional wall-motion abnormalities provides useful information for their differentiation~\citep{ghadri2018internationalii,citro2020multimodality}. We evaluated this task on the AmSC dataset~\selfcitep{chen2026nomogram,zaman2026motion}, a two-center cohort of 1,142 patients, comprising 576 patients with AMI and 566 with TTS. This cohort was not used during pretraining of any of the evaluated models. \method{} achieved the best AUROC of 0.851 on this task, better than 0.817 for EchoCLIP and 0.815 for EchoPrime, the strongest echo-specific foundation models on this task (\Cref{fig:benchmark}g). These results support the application of the pretrained features to disease discrimination in a clinical cohort excluded from pretraining. We next examine how staged training and next-clip prediction contributed to this performance.

\textbf{Learning anatomy and motion in separate stages outperforms joint training.} Existing echocardiography foundation models learn anatomy and motion jointly, optimizing the whole model end to end with a single video-level objective.
In \method{}, the spatial pretraining stage instead trains the spatial encoder to distinguish each frame from the other frames of the same video, so that it learns the anatomy specific to each phase of the cardiac cycle, and the temporal pretraining stage keeps this encoder frozen and teaches the temporal encoder the relationship across frames.
To test whether this separation matters, we compared the model trained in two stages with a model of the same architecture, trained on the same data, in which the spatial and temporal encoders were optimized jointly end to end. Both models were trained without next-clip prediction and for the same number of epochs, and in each iteration of joint training both the spatial and temporal encoders were updated to optimize the same video-level contrastive objective for learning the two-stage model (cf. \Cref{eq:temporal_contrastive}). \Cref{fig:ablation}a shows the relative improvement on each task.  Separating the stages yielded average relative improvements of 0.6\% on cardiac structure tasks and 2.2\% on cardiac motion tasks. The largest relative improvements were in LVEF estimation (+4.0\%), where the mean absolute error decreased from 5.0 to 4.8 percentage points, and in ED and ES detection (+3.0\%), where the mean absolute error decreased from 39.8 to 38.6 ms (\Cref{fig:ablation}a). For AMI versus TTS, the AUROC increased by 1.5\%, from 0.819 to 0.831.

\textbf{Next-clip prediction further improves the performance.} The two objectives of the temporal pretraining stage provide different training signals. Video contrastive learning compares two augmented views of the same clip and learns representations that are consistent across them. Next-clip prediction instead compares two successive clips of the same echocardiogram: given a clip, a lightweight predictor is trained to identify the representation of the clip that immediately follows it among those of the other clips in the batch, so that the representation is rewarded for anticipating how the heart changes over time. To assess its contribution, we compared \method{} with a model trained identically but without the next-clip prediction loss, i.e., the two-stage model described in the last paragraph. \Cref{fig:ablation}b shows the relative improvement on each task. The largest relative improvements were in LVEF estimation (+6.3\%), where the mean absolute error decreased from 4.8 to 4.5 percentage points, and in ED and ES detection (+5.2\%), where it decreased from 38.6 to 36.6\,ms (\Cref{fig:ablation}b). For AMI versus TTS, the AUROC increased by 2.4\%, from 0.831 to 0.851, whereas ASD detection performance decreased slightly from 0.825 to 0.819, a change of $0.7\%$.

\Cref{fig:ablation}c summarizes the two components: next-clip prediction added a further 0.9\% on average on the tasks relying on cardiac structure and 3.2\% on the tasks relying on cardiac motion to the gains from two-stage training, for a total improvement over joint training of 1.6\% and 5.4\%, respectively.

\begin{figure}[tbp]
  \centering
  \includegraphics[width=0.9\textwidth]{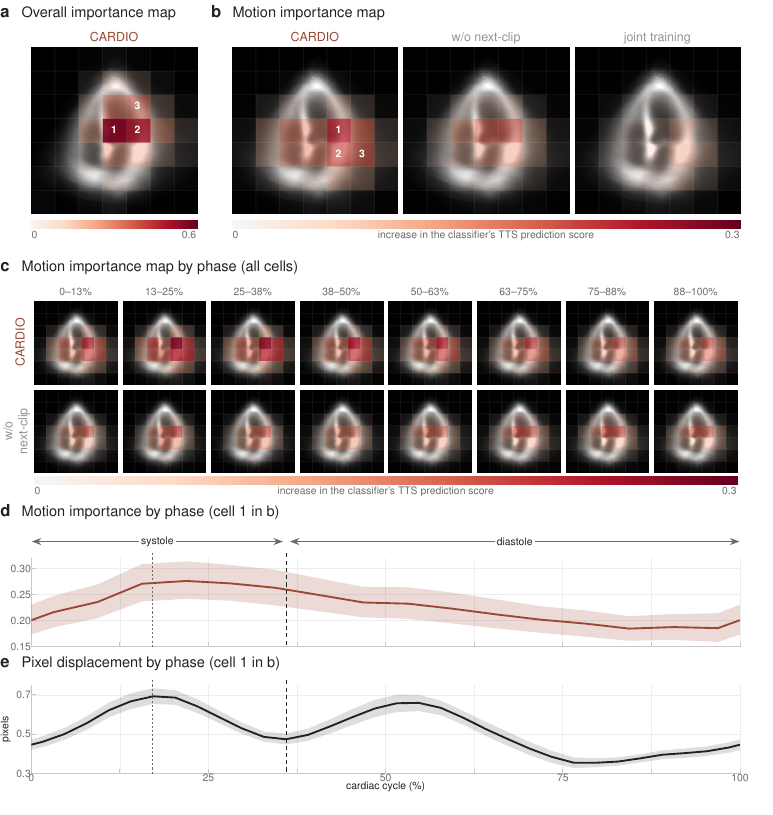}
\caption{\textbf{Perturbation analysis of the fine-tuned classifier on AMI and TTS.}
  Videos were spatially registered and averaged to form the background. Each map divides the view into a $7\times7$ grid of 32-pixel cells and shows the increase in the TTS prediction score (see~\hyperref[sec:visualization]{Perturbation analysis}) when one cell is perturbed, averaged over $n=227$ test videos (122 AMI and 105 TTS).
  \textbf{a}, Overall importance map: the cell is blacked out.
  \textbf{b}, Motion importance map: the cell is held still at the middle frame.
  The three most important cells of \method{} are numbered; cell~2 in \textbf{a} and cell~1 in \textbf{b} are the same cell, in the basal left ventricle.
  \textbf{c}, Motion importance map by cardiac phase, holding each cell still during one of eight equal segments of the clip.
  \textbf{d}, Motion importance of cell~1 in \textbf{b} by cardiac phase.
  \textbf{e}, Frame-to-frame displacement of cell~1 in \textbf{b}, tracked by pyramidal Lucas--Kanade optical flow.
  In \textbf{d} and \textbf{e}, dotted and dashed lines mark peak systolic displacement and end systole; shaded bands show 95\% bootstrap confidence intervals over test videos.}
  \label{fig:motion}
\end{figure}

\textbf{\method{} distinguishes AMI from TTS using both systolic and diastolic motion of the basal left ventricle.} To further understand why the two training components improve performance, and which structure and motion features of the echocardiogram drive the AMI versus TTS classification, we performed a perturbation analysis to compute importance score maps. A test cohort of 227 echocardiograms was spatially registered to a common reference before the analysis, with 122 from the AMI group and 105 from the TTS group. We partitioned each frame into $7\times7$ cells so that each cell covered approximately the same anatomy in every patient and the importance maps could be averaged over the test videos. The importance of a cell is the increase in the classifier's TTS score when the cell is perturbed (see~\hyperref[sec:visualization]{Perturbation analysis}). We perturbed the videos in three ways.

First, for each cell we blacked out its content across all frames of the video while keeping all other cells unperturbed, hiding the structure and motion features in the masked cell. This measures the overall importance of both structure and motion in each cell. The resulting importance map, overlaid on the average of the registered videos, is shown in \Cref{fig:motion}a.  The overall importance was concentrated at the center of the view, in the basal interventricular septum (cell~1 in \Cref{fig:motion}a) and the basal left ventricle adjacent to it (cell~2), with the mid septum above them ranking third (cell~3).

Second, for each cell we replaced its content in all frames with a still image (content of the corresponding cell in the video's middle frame). In this way, we removed the motion of the perturbed cell while preserving its structure, and thus the importance score captured the motion. We computed the importance of each cell for the classifiers fine-tuned from three pretrained models: \method{}, the model without next-clip prediction, and the jointly trained model. The importance maps are shown in \Cref{fig:motion}b. Compared to the overall importance in \Cref{fig:motion}a, the motion importance map from \method{} shifted toward the left side of the heart. The most important cell was the basal left ventricle (cell~1 in \Cref{fig:motion}b left), followed by two cells at the mitral annulus (cells~2 and 3). This basal focus agrees with an earlier saliency analysis of a spatiotemporal network trained for the same task, which attended to the base of the heart near the atrioventricular plane rather than to the apex, where human readers focused~\selfcitep{zaman2024deep}. Without next-clip prediction, motion importance in the basal left ventricle was weaker. With joint training, the importance was much weaker and spread across the view, without a clear focus on the left ventricle.
The strong motion importance of \method{} demonstrated its effectiveness at capturing cardiac motion.

Third, we further investigated the motion importance of each cell at different phases of the cardiac cycle. Specifically, we split the cardiac cycle into 8 segments and held each cell still during one segment at a time, while keeping all other segments and all other cells unperturbed. The results aligned by phase of the cardiac cycle are shown in \Cref{fig:motion}c.
\method{} again showed the strongest motion importance in the basal left ventricle, especially during systole (0--38\% of the cycle) and, to a lesser extent, in early diastole (38--63\%). The model without next-clip prediction showed lower importance that varied less with phase.

Across the cycle, the model fine-tuned from \method{} relied on the motion of the basal left ventricle in both systole and diastole, most strongly in systole. For cell~1 in \Cref{fig:motion}b left, the motion importance of the fine-tuned model from \method{} rose from about 0.20 (at the start of the cycle) to a peak of about 0.28 (at the 20\% of the cycle). It then declined slowly, remaining at about 0.23--0.25 in early diastole (40--55\% of the cycle) before reaching about 0.19 in late diastole (\Cref{fig:motion}d). We also tracked the tissue in the same cell with pyramidal Lucas--Kanade optical flow~\citep{lucas1981iterative,bouguet2001pyramidal} and measured its displacement, the distance it moved per 1/32 of the cycle, averaged over all test videos. The speed showed two peaks, one in systole and one in early diastole at around 55\% of the cycle (\Cref{fig:motion}e). Comparing \Cref{fig:motion}d and \Cref{fig:motion}e, we can see that motion importance peaked with the systolic peak of tissue speed and remained above its late-diastolic level during the early-diastolic one, although without a second peak. The classifier therefore drew on both the contraction and the early relaxation of the basal left ventricle, with the greatest weight on contraction, the phase in which the regional wall-motion abnormalities that distinguish AMI from TTS are typically assessed~\citep{ghadri2018internationalii,citro2020multimodality}.

\ifpreprint
\section{Methods}


\textbf{Datasets.} \method{} was pretrained on echocardiography videos from three public datasets (\Cref{tab:datasets-pretrain}). MIMIC-IV-Echo~\citep{gow2026mimic}, distributed through PhysioNet~\citep{pollard2026physionet}, contains 524,965 videos from 7,173 studies of 4,558 patients in the MIMIC-IV database.
EchoNet-Dynamic~\citep{ouyang2020video} contains 10,030 apical four-chamber videos from Stanford University Hospital. CAMUS~\citep{leclerc2019deep} contains apical two- and four-chamber videos from 500 patients. In total, the pretraining data comprised 535,995 videos from 15,088 patients. Only the videos were used during pretraining; labels, reports and other measurements were never accessed. In each iteration, one video was drawn at random from each MIMIC-IV-Echo study or from each CAMUS patient, or from all EchoNet-Dynamic videos.

\begin{table}[tb]
    \centering
    \caption{Statistics of the datasets used for training. During training, the model only saw the video data and had no access to any labels.}
    \setlength{\tabcolsep}{4pt}
    \begin{tabular}{lrrr}
        \toprule
        Dataset & \# Patients & \# Studies & \# Videos \\
        \midrule
        MIMIC-IV-Echo   & 4{,}558  & 7{,}173  & 524{,}965 \\
        EchoNet-Dynamic & 10{,}030 & 10{,}030 & 10{,}030 \\
        CAMUS           & 500      & 500      & 1{,}000 \\
        \bottomrule
    \end{tabular}
    \label{tab:datasets-pretrain}
\end{table}

\textbf{Model architecture.} \method{} is a factorized video transformer~\citep{arnab2021vivit} composed of a spatial encoder and a temporal encoder (\Cref{fig:architecture}). A clip of 32 frames is divided into tubelets of 2 frames by $14\times14$ patches, giving 16 time steps. The spatial encoder, a vision transformer~\citep{dosovitskiy2021image}, processes each time step independently, and its patch outputs are averaged to give one feature per time step. The temporal encoder, a transformer~\citep{vaswani2017attention}, takes the sequence of frame features and models the relationships among them over time; its outputs are averaged to give the embedding of the clip. The spatial encoder was initialized from DFN2B-CLIP ViT-B/16~\citep{fang2024data,radford2021learning}, an image model pretrained on natural images paired with text, and the temporal encoder was randomly initialized.

\begin{figure}[tbp]
    \centering
    \includegraphics[width=\textwidth]{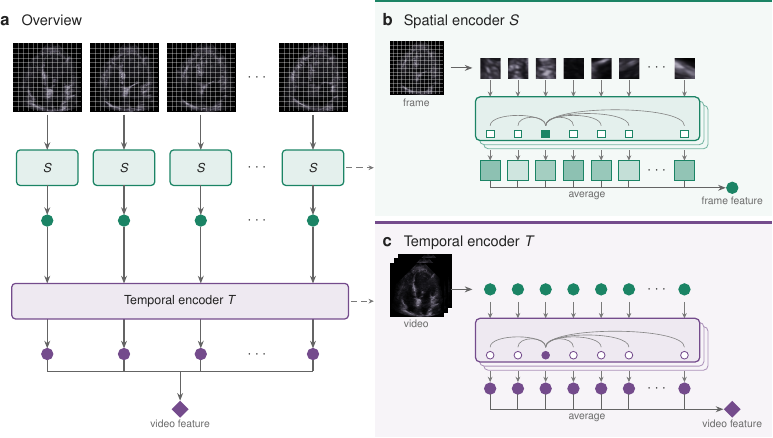}
    \caption{\textbf{Architecture of \method{}.}
      \textbf{a}, \method{} is a factorized video transformer. The spatial encoder $S$ encodes each time step independently into a frame feature, and the temporal encoder $T$ models the relationships among the frame features.
      \textbf{b}, The spatial encoder $S$ divides each time step into patches of pixels and applies self-attention among them. The output tokens are averaged into the frame feature.
      \textbf{c}, The temporal encoder $T$ applies self-attention among the frame features of the clip. Its output tokens are averaged into the video feature.}
    \label{fig:architecture}
\end{figure}

\textbf{Spatial Pretraining (Stage 1): learning cardiac anatomy from individual frames.} In the first stage, only the spatial encoder was trained with frame contrastive learning and the temporal encoder was not trained. For every sampled frame group (2 frames) $f$, two augmentations \(\mathcal{A}(f), \mathcal{A}'(f)\) were generated as positive pair for the contrastive loss, where \(\mathcal{A}\) and \(\mathcal{A}'\) are two random data augmentations. The spatial encoder \(S\) (parameterized by \(\theta_{1}\)) generates (normalized) frame-level representations \(S_{\theta_{1}}(\mathcal{A}(f)), S_{\theta_{1}}(\mathcal{A}'(f))\) for each input frame group, and the loss maximizes the cosine similarity between the representations of positive pairs and minimizes the cosine similarity between the representations of all other pairs. Mathematically, let \(\mathcal{D}\) denote the set of all frame groups from the training dataset, and let \(s_{ij}:= S_{\theta_{1}}(\mathcal{A}(f_{i}))^{\top}S_{\theta_{1}}(\mathcal{A}'(f_{j}))\) denote the cosine similarity between the embeddings of two frame groups \(f_{i}, f_{j}\). We optimized the robust global contrastive loss following FastCLIP~\citep{wei2024fastclip}:
\begin{equation}
    \min_{\theta_{1}, \tau\geq \tau_{0}} \mathbb{E}_{\mathcal{A}, \mathcal{A}'} \frac{\tau}{|\mathcal{D}|} \sum_{i\in \mathcal{D}} \log\left(\varepsilon+ \frac{1}{|\mathcal{D}|- 1}\sum_{j\in \mathcal{D}\backslash \{i\}} \exp\left(\frac{s_{i, j}- s_{i, i}}{\tau}\right)\right) +\rho\tau,
\end{equation}
where \(\tau\) is the temperature parameter, and \(\tau_0> 0, \rho> 0\) are hyperparameters.
Frames of the same video share the patient, view and acquisition settings, so telling two frames from the same video apart requires the encoder to represent what changes over the cardiac cycle, such as the size and shape of the chambers, the thickness of the walls and the position of the valves. This stage of pretraining ran for 50 epochs.

\textbf{Temporal Pretraining (Stage 2): learning cardiac motion across frames.} In the second stage, the spatial encoder was frozen and the temporal encoder was trained on its frame features. The temporal encoder \(T\) (parameterized by \(\theta_{2}\)) was trained with two objectives. In video contrastive learning, two augmented views of the same clip \(\mathcal{A}(v), \mathcal{A}'(v)\) formed a positive pair and the other clips in the batch served as negatives. In next-clip prediction, two adjacent clips \(v, \hat{v}\) were sampled from the same video, and both were embedded by the encoder. A lightweight MLP predictor \(P\) (parameterized by \(\theta_{3}\)) produced a predicted embedding of the later clip given the embedding of the earlier one. The temporal encoder and the predictor were trained to predict the embedding of the true later clip among the embeddings of all other clips in the batch. Mathematically, the video embedding of a clip \(v\) with augmentation \(\mathcal{A}\) is given by \(e(v):= T_{\theta_{2}}(\{S_{\theta_{1}}(f): f\in v\})\). Let \(\mathcal{D}'\) denote the set of all clips from the training dataset, and let \(s'_{ij}:= e(v_{i})^{\top}e(v_{j})\) denote the cosine similarity between the embeddings of two clips \(v_{i}, v_{j}\), the video contrastive loss can be written as
\begin{equation}
    \label{eq:temporal_contrastive}
    \mathcal{L}_{\mathrm{con}}(\theta_{2}, \tau)= \mathbb{E}_{\mathcal{A}, \mathcal{A}'} \frac{\tau}{|\mathcal{D}'|} \sum_{i\in \mathcal{D}'} \log\left(\varepsilon+ \frac{1}{|\mathcal{D}'|- 1}\sum_{j\in \mathcal{D}'\backslash \{i\}} \exp\left(\frac{s'_{i, j}- s'_{i, i}}{\tau}\right)\right) +\rho\tau.
\end{equation}
Let \(\hat{e}(v):= T_{\theta_{2}}(\{S_{\theta_{1}}(f): f\in v_{\mathrm{next}}\})\) denote the video embedding of the clip immediately after clip \(v\). The next-clip prediction loss was formulated as a two-way contrastive loss: 
\begin{align}
    &\mathcal{L}_{\mathrm{pred}}(\theta_{2}, \theta_{3}, \tau')= \\
    &\mathbb{E}_{\mathcal{A}, \mathcal{A}'} \frac{\tau'}{|\mathcal{D}'|} \sum_{i\in \mathcal{D}'} \log\left(\varepsilon+ \frac{1}{|\mathcal{D}'|- 1}\sum_{j\in \mathcal{D}'\backslash \{i\}} \exp\left(\frac{P_{\theta_{3}}(e(v_{i}))^{\top}\hat{e}(v_{j})- P_{\theta_{3}}(e(v_{i}))^{\top}\hat{e}(v_{i})}{\tau'}\right)\right) \nonumber \\
    +&\mathbb{E}_{\mathcal{A}, \mathcal{A}'} \frac{\tau'}{|\mathcal{D}'|} \sum_{i\in \mathcal{D}'} \log\left(\varepsilon+ \frac{1}{|\mathcal{D}'|- 1}\sum_{j\in \mathcal{D}'\backslash \{i\}} \exp\left(\frac{\hat{e}(v_{i})^{\top}P_{\theta_{3}}(e(v_{j}))- \hat{e}(v_{i})^{\top}P_{\theta_{3}}(e(v_{i}))}{\tau'}\right)\right) \nonumber \\
    +&2\rho\tau'. \nonumber
\end{align}
Hence, the optimization problem for Stage 2 is to optimize the sum of the above two losses:
\begin{equation}
    \min_{\theta_2,\theta_3,\, \tau\geq\tau_0,\, \tau'\geq\tau_0} \mathcal{L}(\theta_{2}, \theta_{3}, \tau, \tau'):= \mathcal{L}_{\mathrm{con}}(\theta_{2}, \tau)+ \mathcal{L}_{\mathrm{pred}}(\theta_{2}, \theta_{3}, \tau').
\end{equation}
The predictor was discarded after pretraining. This stage of pretraining ran for 30 epochs.
\fi

\section{Discussion}

We developed \method{}, a self-supervised echocardiography foundation model that learns cardiac anatomy and cardiac motion in separate stages and supervises the learning of motion directly with a next-clip prediction objective. Pretrained on 536K echocardiography videos from 15K patients without labels or reports, \method{} achieved the best mean rank across seven downstream tasks of cardiac structure and cardiac motion, ahead of models pretrained on more than 20 times as many videos paired with clinical reports and of video-only models pretrained on a similar number of videos. On the differentiation of AMI from TTS, which rests largely on the pattern of regional wall motion, \method{} reached an AUROC of 0.851 on the AmSC dataset, compared with 0.817 for the strongest existing foundation model. And on the detection of ASD, it reached 0.819, compared with 0.809 for EchoPrime. Controlled comparisons showed that staged training and next-clip prediction each contributed to this performance, with larger gains on the tasks of cardiac motion than on those of cardiac structure. These results suggest that, for echocardiography foundation models, how a model is trained can matter as much as how much data it is trained on.

The benefit of staged training can be understood from what each objective rewards. For joint spatial-temporal learning objectives used in prior studies, the model has little incentive to resolve the anatomy at any particular phase of the cardiac cycle, but focuses on learning a summary of the whole video. For \method{}, the spatial pretraining stage contrasts each frame with other frames of the same video, which can only be solved by encoding phase-specific anatomy. Freezing the spatial encoder during the temporal pretraining stage then protects these representations from being overwritten by the video-level objective. It also provides the temporal encoder with a stable input space so that its capacity is devoted to relationships across frames.

Staged pretraining determines what the temporal encoder receives as input, whereas the objective of the temporal pretraining stage determines what it learns from that input. Video contrastive learning  has  proved effective for learning video representations, including those of echocardiograms~\citep{holste2024efficient}. Our next-clip prediction adds a complementary signal that targets cardiac motion more directly: whereas the contrastive objective relates different views  of the same segment, the next-clip prediction objective relates a segment to the one that follows it, so the representation is trained to anticipate how the heart changes over time. Its gains were concentrated in the tasks that rely on cardiac motion, consistent with this role.

The AMI versus TTS task illustrates why this matters clinically. Both conditions can present with chest pain, elevated cardiac biomarkers and regional wall-motion abnormalities~\citep{ghadri2018international,templin2015clinical}, and diagnosing them depends largely on the pattern and extent of abnormal contraction~\citep{ghadri2018internationalii,citro2020multimodality}. Telling them apart matters because TTS carries its own risks of in-hospital death and major adverse cardiovascular events~\citep{chen2026nomogram,dai2026integrating}, and male patients with TTS are hemodynamically more vulnerable~\citep{dai2026hemodynamic}. For this task on the AmSC dataset, \method{} achieved the highest discrimination among all models, and its fine-tuned classifier relied on the timing of regional contraction and relaxation rather than on static anatomy alone (\Cref{fig:motion}), a pattern that weakened without next-clip prediction.

Earlier work on this cohort indicates how difficult the AMI versus TTS task is for both AI models and clinicians. A previous study~\selfcitep{zaman2021spatio} trained a spatio-temporal convolutional network on apical four-chamber videos of 300 patients (160 with AMI and 140 with TTS) and obtained an AUROC of 0.787 under ten-fold cross-validation. On the same videos, the majority vote of 49 readers, including 30 board-certified cardiologists, reached an AUROC of 0.699. The readers' errors fell mainly on TTS: on average, 54.3\% of them identified TTS correctly, compared with 79.4\% for AMI. Under five-fold cross-validation on 1,142 patients from the expanded cohort, \method{} reached an AUROC of 0.851.

ASD detection complements the AMI versus TTS task in both disease mechanism and patient population. AMI and TTS are acquired diseases of the left ventricle in adults, whereas ASD is a congenital defect that causes volume overload of the right heart~\citep{silvestry2015guidelines} and is diagnosed from childhood through adulthood~\citep{brida2022atrial}. The two cohorts also came from different regions. AmSC was collected at two centers in the United States, and its patients with TTS had a median age of 65 years and were mostly women. CardiacNet-ASD was collected at four hospitals and released by investigators in China. \method{} achieved first place on both tasks, suggesting that the anatomy and motion it learns transfer across diseases and patient populations.

\method{} demonstrated that a training paradigm specifically designed to learn anatomy and cardiac motion for echocardiograms yields a better model, which complements the two prevailing routes of echocardiography foundation models. The first route focuses on increasing data scale, from 286 thousand echocardiogram videos in EchoFM~\citep{kim2025echofm} to 12 million video-report pairs in EchoPrime~\citep{vukadinovic2026comprehensive} and 18 million videos in the largest EchoJEPA model~\citep{munim2026echojepa}, which has not been publicly released. \method{} was trained on only 536 thousand videos but still performed better than or comparably to the released models we evaluated. The second route adapts self-supervised learning methods from natural images and videos: EchoCLR combines contrastive learning with a frame re-ordering task~\citep{holste2024efficient}, EchoFM~\citep{kim2025echofm} and Echo-Vision-FM~\citep{zhang2025echo} leverage masked video modeling, and EchoJEPA predicts the representations of masked spatiotemporal regions in latent space~\citep{munim2026echojepa}. Several of these approaches add echocardiography-specific elements, such as same-patient positives and cardiac periodicity, but each retains a single video-level objective in which anatomy and motion are learned jointly. \method{} instead designs its objectives around what an echocardiogram contains. Because this design does not depend on data scale, it can be combined with the larger archives used by the first route.

The limitations of \method{} mainly lie in its training scale and data fusion capability. First, \method{} was pretrained at a relatively small scale. Pretraining \method{} on larger and more diverse multi-institutional archives, characterizing its scaling behavior and evaluating it across additional sites and populations are important next steps. Second, \method{} is a single-view model that represents one echocardiography video at a time, whereas a clinical echocardiographic study comprises dozens of videos from multiple standard views together with Doppler recordings, and many diagnoses require integrating information across them. Extending \method{} to the study level is a natural next step.

In summary, \method{} shows that echocardiography foundation models benefit from training designed around the structure of echocardiographic data rather than adapted directly from natural images and videos. By learning anatomy and motion explicitly, in separate stages and with an objective that directly supervises how the heart moves, \method{} learns transferable representations from substantially less data than existing models. As echocardiography foundation models move toward clinical use, training recipes that learn efficiently from unlabeled video may help make such models attainable for institutions with limited resources, including rural hospitals served by AI-assisted point-of-care ultrasound networks~\citep{chang2025ai,chang2024deep}.


\newpage

\appendix

\ifpreprint
\section{More Details on Methods}
\label{sec:methods}
\else
\section{Methods}\label{sec:methods}
\fi

\ifpreprint \subsection{Data}

\textbf{Evaluation Datasets.} Four additional datasets were used only for evaluation and were not used to pretrain \method{} (\Cref{tab:datasets}).
The AMI versus TTS task was evaluated on the AmSC dataset~\citep{chen2026nomogram,zaman2026motion}, a private cohort of 1,142 patients from two centers (the University of Iowa Health Care Medical Center and Washington University Medical Center in St.~Louis) with one video per patient.
EchoNet-LVH~\citep{duffy2022high} contains 12,000 parasternal long-axis videos from routine clinical care at Stanford Medicine, with measurements of the interventricular septal thickness, the left ventricular posterior wall thickness and the left ventricular internal diameter.
CardiacNet-ASD~\citep{yang2024cardiacnet} contains apical four-chamber videos collected at four hospitals, each labeled by experienced physicians as showing an atrial septal defect (ASD) or not.
EV9V~\citep{gou2026spatio} contains 5,138 transthoracic videos of 703 patients. Each video is labeled with one of nine standard views: parasternal long axis, main pulmonary artery long axis, four parasternal short-axis views at different levels, apical four-chamber, apical five-chamber and subcostal four-chamber.

\begin{table}[tb]
    \centering
    \caption{Statistics of the datasets used for training and evaluation. During training, the model only saw the video data and had no access to any labels. AmSC, EchoNet-LVH, CardiacNet-ASD and EV9V were used only in evaluation and not in training.}
    \setlength{\tabcolsep}{4pt}
    \begin{tabular}{llrrr}
      \toprule
      Dataset & Evaluation task & Patients & Studies & Videos \\
      \midrule
      \multicolumn{5}{l}{\textit{Pretraining only}} \\
      MIMIC-IV-Echo   & --                    & 4{,}558  & 7{,}173  & 524{,}965 \\
      \midrule
      \multicolumn{5}{l}{\textit{Pretraining (videos only) and evaluation}} \\
      EchoNet-Dynamic & ED/ES detection; LVEF & 10{,}030 & 10{,}030 & 10{,}030 \\
      CAMUS           & Segmentation          & 500      & 500      & 1{,}000 \\
      \midrule
      \multicolumn{5}{l}{\textit{Evaluation only}} \\
      EV9V            & View classification   & 703      & -        & 5{,}138 \\
      EchoNet-LVH     & LV dimensions         & -        & -        & 12{,}000 \\
      CardiacNet-ASD  & ASD detection         & -        & 226      & 226 \\
      AmSC            & AMI vs TTS            & 1{,}142  & 1{,}142  & 1{,}142 \\
      \bottomrule
    \end{tabular}
    \label{tab:datasets}
\end{table}

\textbf{Video preprocessing.} Echocardiography videos are acquired at different frame rates and vary in length. Sampling a fixed number of consecutive frames, as is common for video models~\citep{vukadinovic2026comprehensive,munim2026echojepa}, therefore covers a physiological interval that depends on the frame rate: 16 frames span 0.32\,s at 50 frames per second but 0.53\,s at 30 frames per second, and may cover only part of a cardiac cycle. We instead sampled every pretraining clip from a window of fixed duration (1.6\,s) that contains at least a complete cardiac cycle for most patients. The number of frames in the window was computed from the frame rate of each video, and 32 frames were taken at evenly spaced positions across the window, starting at a random time point. Videos shorter than 1.6\,s were repeated to satisfy the length requirement. Frames were resized to $224\times224$ pixels and normalized with the pixel mean and standard deviation of each dataset. As augmentation, we applied a random resized crop (scale 0.5--1, aspect ratio 3:4 to 4:3), with the same crop for all frames of a clip, and no flips or color changes.
\else \input{methods/data-journal} \fi

\ifpreprint \subsection{Pretraining}

\textbf{Model architecture.} The spatial encoder is a vision transformer~\citep{dosovitskiy2021image} with 6 transformer blocks, 768 channels and 12 attention heads. The temporal encoder is a transformer with 6 blocks. During pretraining, projection heads (two-layer perceptrons with 128 outputs) mapped frame and clip embeddings to the spaces in which the contrastive losses are computed; they were discarded after pretraining.

\textbf{Comparison models for staged training and next-clip prediction.} To test whether separating the stages matters, we trained a jointly optimized model with the same architecture, initialization, pretraining data and objectives as \method{} without the next-clip prediction loss, for the same total number of epochs (80). To test the contribution of next-clip prediction, we trained a model identical to \method{} except that the next-clip prediction loss was removed from Stage 2.\else \input{methods/pretraining-journal} \fi

\subsection{Evaluation}\label{sec:eval}

\textbf{Downstream tasks.} We evaluated the models on seven tasks. On EV9V, CAMUS, EchoNet-LVH and EchoNet-Dynamic, we used the training, validation and test sets released with each dataset without modification. CardiacNet-ASD has no released split and AmSC is a private cohort, so on these two datasets we used five-fold cross-validation, as described below. On every dataset, the test set was used only for the final evaluation and never for fine-tuning or model selection.

\textbf{Fine-tuning protocol.} All models were fine-tuned with the same protocol. The encoder was fine-tuned end to end together with a task head. For LVEF, left ventricular dimensions, ED and ES detection and classification, the head was a three-layer perceptron applied to the video embedding. For segmentation, the head was a linear layer that mapped the video embedding to 256-channel $14\times14$ feature maps, followed by bilinear upsampling to $224\times224$ and two convolutional layers that output per-pixel class scores. At test time, predictions were averaged over 5 random clips per video. The checkpoint with the best validation performance was evaluated on the test set.

\textbf{Random seeds and cross-validation.} Each model was fine-tuned on each task three times with different random seeds. The seed changed the initialization of the task head (and of the temporal encoder for No echo pretraining), the order of the training mini-batches, data augmentation and clip sampling during fine-tuning, and the clips sampled at test time. On CardiacNet-ASD and AmSC, the seed also set the cross-validation folds. The videos (CardiacNet-ASD) or patients (AmSC) were divided into five folds stratified by label. Each fold served once as the test set, and the other four were split, again stratified by label, into 85\% for training and 15\% for validation. The score of a run was the mean AUROC over the five test folds.
\begin{itemize}
\item For view classification, models assigned each EV9V~\citep{gou2026spatio} video to one of the nine views. The released split assigns all videos of a patient to the same set: 3,683 videos of 504 patients for training, 567 videos of 72 patients for validation and 888 videos of 127 patients for testing. Performance was measured by accuracy.
\item For cardiac structure segmentation, models segmented the left ventricular cavity, the left ventricular myocardium and the left atrium in CAMUS~\citep{leclerc2019deep} apical two- and four-chamber videos. The released split assigns 400 patients (800 videos) to training, 50 patients (100 videos) to validation and 50 patients (100 videos) to testing. Performance was measured by the Dice coefficient averaged over the three structures and the two views.
\item For left ventricular dimension measurement, models predicted four measurements of EchoNet-LVH~\citep{duffy2022high} videos in centimeters: the interventricular septal thickness (IVSd), the left ventricular posterior wall thickness (LVPWd) and the left ventricular internal diameter (LVIDd) at end-diastole, and the left ventricular internal diameter at end-systole (LVIDs). The released split is defined over videos: 10,490 for training, 1,167 for validation and 343 for testing. Performance was measured by the mean absolute error averaged over the four measurements.
\item For ASD detection, models classified each CardiacNet-ASD~\citep{yang2024cardiacnet} video as showing an atrial septal defect or not. After removing one video that was released under both labels, 226 videos remained (96 with and 130 without ASD). Since the dataset provides no patient identifiers, the cross-validation folds were formed over videos. Performance was measured by the area under the receiver operating characteristic curve (AUROC).
\item For end-diastole (ED) and end-systole (ES) detection, models located the ED and ES frames traced in EchoNet-Dynamic~\citep{ouyang2020video} videos. The released split contains one video per patient: 7,465 videos for training, 1,288 for validation and 1,277 for testing. For each input frame, the model output probabilities of being ED / ES / neither. The estimated ED and ES were the frames with the highest probability of each, and performance was measured by the average absolute time between the estimated and traced frames in milliseconds.
\item For LVEF estimation, models predicted the LVEF of EchoNet-Dynamic videos, using the same split in the ED and ES detection task. Performance was measured by the mean absolute error in percentage points.
\item For AMI versus TTS classification, models classified each AmSC~\citep{chen2026nomogram,zaman2026motion} video as showing AMI or TTS. The cohort comprises 1,142 patients with one video each (576 AMI and 566 TTS; \ifanonymous592 and 550 patients from two US academic medical centers, respectively\else592 patients from the University of Iowa Health Care Medical Center and 550 from Washington University Medical Center in St.~Louis\fi). Patients from the two centers were pooled before the folds were formed, so every fold contains patients from both centers. Performance was measured by the AUROC.
\end{itemize}

\textbf{Baselines.} We compared \method{} with five echocardiography foundation model baselines: EchoCLIP~\citep{christensen2024vision} and EchoPrime~\citep{vukadinovic2026comprehensive}, which were pretrained on echocardiography videos paired with clinical reports, and EchoFM~\citep{kim2025echofm}, Echo-Vision-FM~\citep{zhang2025echo} and EchoJEPA~\citep{munim2026echojepa}, which were pretrained on videos only. Each model was initialized from its publicly released weights and fine-tuned with the protocol above.
For EchoJEPA, we used the released ViT-L checkpoint pretrained with the V-JEPA~2.1 objective on MIMIC-IV-Echo (\texttt{vjepa21\_vitl\_mimic\_pt117}). We used the average of its output tokens as the clip embedding. As a reference without echocardiography pretraining, we fine-tuned the \method{} architecture initialized only from DFN2B-CLIP~\citep{fang2024data,radford2021learning}, with a randomly initialized temporal encoder, and refer to it as No echo pretraining.

\subsection{Perturbation analysis} \label{sec:visualization}

\textbf{Importance maps.}
The perturbation analysis was performed on 122 AMI and 105 TTS test videos. Each video was registered and resized to $224\times224$ pixels, and divided into a $7\times7$ grid of $32\times32$-pixel cells. 
To measure overall importance including structure and motion, the cell was blacked out in all frames of the video. To measure motion importance, the cell was held still by replacing its pixels in every frame with those of the video's middle frame.

We defined the prediction score of TTS of the classifier as the difference between the logit of the TTS label and that of the AMI label, i.e., $s=\mathrm{logit}_{\rm TTS}-\mathrm{logit}_{\rm AMI}$, and measured the effect of a perturbation as the increase in this score,
\begin{equation}
  d = s_{\rm perturbed}-s_{\rm original},
\end{equation}
so that a positive $d$ means the perturbation moves the prediction towards TTS. Perturbing cell $(j,k)$ of video $i$ gives $d_{ijk}$, for $i=1,\dots,N$ and $j,k=1,\dots,7$, where $N$ is the number of test videos. The class means are
\begin{equation}
  \bar{d}_{{\rm AMI},jk}=\frac{1}{N_{\rm AMI}}\sum_{i\in\mathcal{D}_{\rm AMI}} d_{ijk},
  \qquad
  \bar{d}_{{\rm TTS},jk}=\frac{1}{N_{\rm TTS}}\sum_{i\in\mathcal{D}_{\rm TTS}} d_{ijk},
\end{equation}
where $\mathcal{D}_{\rm AMI}$ and $\mathcal{D}_{\rm TTS}$ are the sets of AMI and TTS test videos. \Cref{fig:motion}a,b shows their average, $\frac{1}{2}(\bar{d}_{{\rm AMI},jk}+\bar{d}_{{\rm TTS},jk})$, so that both classes contribute equally despite their different sizes.

\textbf{Motion importance by phase.}
To measure motion importance over the cardiac cycle, each video was split into non-overlapping 1.6-s windows of 32 frames, and each window was split into eight 0.2-s blocks of four frames. The cell was held still within one block at a time by replacing its pixels in the four frames of the block with those of the block's third frame (a block of four frames has no single middle frame), and the resulting score $d$ was assigned to the frames of that block. To align videos by cardiac phase, each cycle from one annotated end-diastolic (ED) frame to the next was resampled to 16 phase bins (0\% = ED), and the cycles of each video were averaged. This gives $d_{ijkp}$ for phase bins $p=1,\dots,16$, which were averaged over the videos of each class and over the two classes as above. \Cref{fig:motion}d shows the 16 phase bins of cell~1 in \Cref{fig:motion}b, and \Cref{fig:motion}c shows all cells, with adjacent bins averaged into eight panels for display.

\textbf{Tissue motion.}
To relate motion importance to the motion itself, we tracked the tissue in the cell with the largest motion importance for \method{} (cell~1 in \Cref{fig:motion}b) through each ED-to-ED cycle of the registered videos, using pyramidal Lucas--Kanade optical flow~\citep{lucas1981iterative,bouguet2001pyramidal} with a $21\times21$-pixel window and three pyramid levels. On the ED frame, up to 20 points were tracked inside the cell at the strongest corners~\citep{Shi-1994-16087}, at least 3 pixels apart. A point was discarded once the tracker lost it or its forward--backward error~\citep{kalal2010forward} exceeded one pixel, and a cycle was used only if at least three points were tracked through all of it.

The point positions were resampled to 33 evenly spaced phases of the cycle, and the frame-to-frame displacement (over each 1/32 of the cycle) was averaged over the points and over the cycles of each video. As for the importance maps, we computed the mean displacement curve of each class, smoothed it with a Savitzky--Golay filter~\citep{savitzky1964smoothing} (window 11, order 2, wrapped around the cycle), and averaged the two classes. \Cref{fig:motion}e shows this curve with a 95\% confidence interval from 2,000 bootstrap resamples of the videos within each class. Because end systole was not annotated, we placed it at the minimum of this curve between its systolic and early-diastolic peaks (36\% of the cycle).

\subsection{Computing hardware and software}

We used Python (v3.10), PyTorch (v2.9) and TorchVision for model training and evaluation, scikit-learn for evaluation metrics, OpenCV for video preprocessing, and pydicom and nibabel for reading DICOM and NIfTI files. Pretraining was distributed across 8 NVIDIA H200 GPUs with PyTorch DistributedDataParallel, and fine-tuning used 2 H200 GPUs.



\section{Data availability}

MIMIC-IV-Echo is available to credentialed users through PhysioNet (\url{https://physionet.org/content/mimic-iv-echo/}). EchoNet-Dynamic (\url{https://echonet.github.io/dynamic/}) and EchoNet-LVH (\url{https://echonet.github.io/lvh/}) are available from Stanford University under its research use agreements. CAMUS is available at \url{https://www.creatis.insa-lyon.fr/Challenge/camus/}, CardiacNet at \url{https://github.com/xmed-lab/CardiacNet}, and EV9V is available at \url{https://huggingface.co/datasets/bgx666/EV9V} under the CC BY 4.0 licence. The AmSC dataset is not publicly available.

\section{Code availability}

The code and pretrained model checkpoints will be released publicly upon acceptance of the paper.

\ifpreprint\else\bibliography{main}\fi

\ifanonymous\else
\section*{Acknowledgements}

This research used the VISION GPU-accelerated computing platform at Texas A\&M University System.

\section*{Author contributions}

X.Wei, S.G. and T.Y. designed the approach. X.Wei and S.G. prepared the publicly available datasets, conducted the experiments and trained the model. F.A.Z., Y.C., X.Wu and K.L. prepared the AmSC dataset. X.Wu and K.L. provided clinical interpretation for the results of the model. X.Wei, S.G. and T.Y. wrote the manuscript and incorporated feedback from all other authors.
\fi

\section*{Competing interests}

The authors declare no competing interests.

\ifanonymous\else
\section*{Materials \& Correspondence}

Correspondence and material requests should be addressed to Tianbao Yang.
\fi

\vskip 0.2in
\bibliography{main}

\end{document}